\documentclass{article}

\usepackage{iclr2026_conference,times}

\usepackage[utf8]{inputenc} %
\usepackage[T1]{fontenc}    %
\usepackage{hyperref}       %
\usepackage{url}            %
\usepackage{booktabs}       %
\usepackage{amsfonts}       %
\usepackage{nicefrac}       %
\usepackage{microtype}      %
\usepackage{xcolor}         %
\usepackage{pifont} % for \ding
\usepackage{graphicx}
\usepackage{tikz}
\usepackage{subcaption}
\usepackage{wrapfig}
\usepackage{amssymb}
\usepackage{enumitem}
\usepackage{amsmath}

\usepackage{booktabs}
\usepackage{multirow}

\usepackage{graphicx}
\usepackage{subcaption}  

\definecolor{darkblue}{rgb}{0, 0, 0.5}
\hypersetup{colorlinks=true, citecolor=darkblue, linkcolor=darkblue, urlcolor=darkblue}

\usepackage{amsmath,amsfonts}

\makeatletter
\newcommand{\ve}{\@ifnextchar\bgroup{\velong}{{\bm{e}}}}
\newcommand{\velong}[1]{{\bm{#1}}}
\makeatother

\def\ve{{\mathbf{e}}}

\DeclareMathAlphabet{\mathsfit}{\encodingdefault}{\sfdefault}{m}{sl}
\SetMathAlphabet{\mathsfit}{bold}{\encodingdefault}{\sfdefault}{bx}{n}

\title{CPformer: A Multi-Scale Cross-Patch Transformer for Time Series Forecasting}

\author{%
    Sanjeev Shrestha \hspace{2em} Hui Liu \hspace{2em} Yifan Zhang \hspace{2em} \\
    Department of Computer Science, Missouri State University\\
    \texttt{\{ss472s, HuiLiu, YifanZhang\}@MissouriState.edu}
}

\iclrfinalcopy
\begin{document}

\maketitle

\begin{abstract}

Time series often exhibit short-term fluctuations, recurring patterns, and long-term trends that interact across multiple temporal scales. Although patch-based Transformers have demonstrated strong forecasting performance, relying on a single patch size or encoding multiple patch scales independently may restrict their ability to directly capture cross-scale temporal dependencies. To address this limitation, we propose CPformer, a Multi-Scale Cross-Patch Transformer for time series forecasting. CPformer jointly encodes patches of configurable lengths within a single Transformer encoder. Its Cross-Patch Attention mechanism captures intra-scale dependencies through local and strided connections and enables bidirectional information exchange between temporally overlapping patches across scales. Across nine benchmark datasets, CPformer achieves the lowest MAE in 33 of 36 dataset–horizon combinations and the lowest MSE in 11. For a 720-step input sequence with patch sizes of 24, 48, and 96, CPformer permits 85.7\% fewer query-key pairs than full attention under the evaluated attention settings. Code is available at \href{https://github.com/sanzexstha/cpformer}{https://github.com/sanzexstha/cpformer}.

\end{abstract}

\section{Introduction}
Multivariate time series forecasting supports electricity demand planning~\citep{HONG2016914}, traffic management~\citep{6894591}, and weather prediction~\citep{wu2023corrformer}. The predictive value of a short-term pattern often depends on its broader temporal context. For example, a sharp rise in electricity demand may signal the onset of a recurring morning peak or a brief departure from an otherwise stable demand profile. Comparing the shape and timing of the rise with the daily demand cycle can help a forecaster assess whether elevated demand is likely to persist.

Transformer-based forecasting models use attention to capture temporal dependencies among past observations~\citep{timeseriessurvey}. Patch-based models shorten the token sequence by grouping consecutive observations into patches. For example, PatchTST~\citep{patchtst} represents each variable as a sequence of tokens, each encoding a segment of the time series. This representation preserves local structure while allowing attention to span a long input window. Patch length determines how the model represents events such as a rise in demand. For a fixed input window partitioned into non-overlapping patches, shorter patches provide finer temporal resolution but may spread a single event across several tokens. Longer patches capture a broader interval in each token but may obscure short-lived changes.

\begin{figure}[t]
    \centering
    \includegraphics[width=\linewidth]{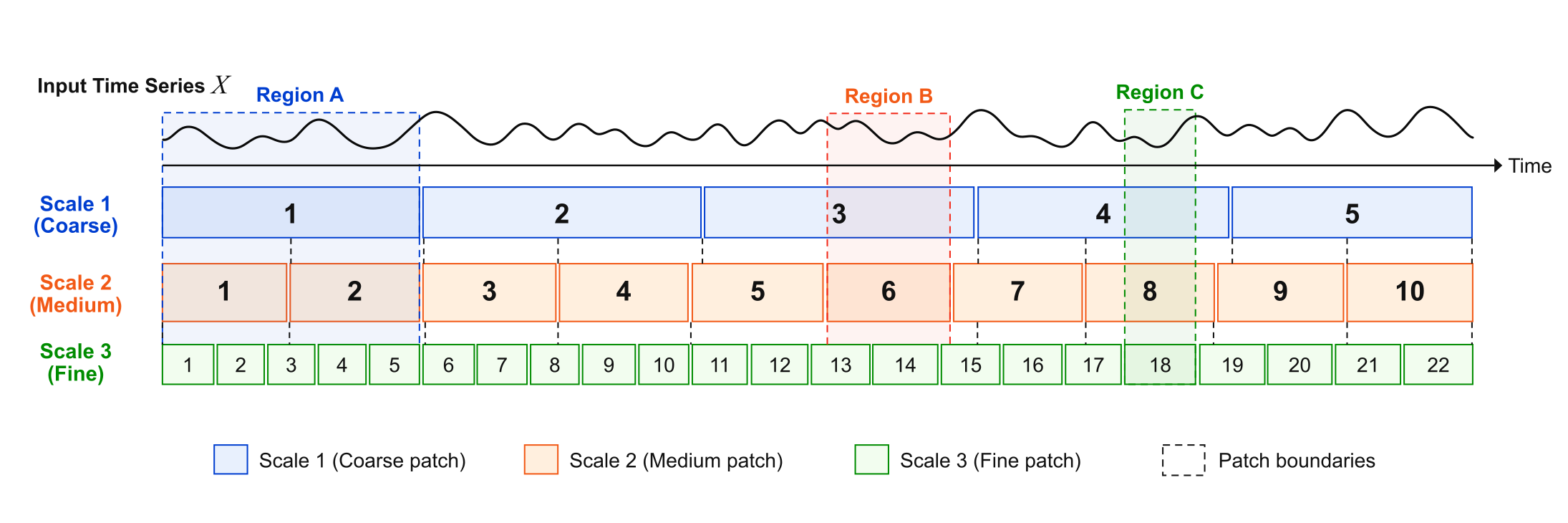}
    \caption{Temporal overlap across three patch scales. The shaded regions highlight the intervals covered by coarse patch~1 (A), medium patch~6 (B), and fine patch~18 (C). In Region~B, fine patch~14 overlaps both medium patch~6 and coarse patch~3.}
    \label{fig:overlap_motivation}
\end{figure}

Figure~\ref{fig:overlap_motivation} illustrates this trade-off. In Region~A, one coarse-scale patch spans the same interval as five fine-scale patches. Multi-scale models combine information across resolutions in different ways. Crossformer~\citep{crossformer} progressively merges adjacent segments in a hierarchical encoder, whereas MTPNet~\citep{multiscale} fuses features across successive levels of a Transformer pyramid. When a single encoder processes all scales jointly, which patches should attend directly to one another across scales? Under full self-attention, fine-scale patch~14 in Region~B can attend to all five coarse-scale patches and all ten medium-scale patches. These include coarse-scale patch~1 in Region~A and medium-scale patch~8, which contains Region~C. Neither shares any observations with patch~14. Although the model can learn to downweight individual connections, full self-attention permits all \(N^2\) directed query–key pairs, where \(N\) is the total number of tokens across scales.

We propose Cross-Patch Attention to connect local events directly to their broader temporal context. Two patches at different scales can attend to each other if and only if they share at least one observed time step. In Figure~\ref{fig:overlap_motivation}, fine-scale patch~14 lies entirely within medium-scale patch~6 and coarse-scale patch~3. The overlap rule therefore reduces the number of permitted cross-scale keys for this query from 15 to 2. Patch~14 can draw on the surrounding patterns at both coarser resolutions, while patches~6 and~3 can incorporate the local variation captured by patch~14. Temporal overlap determines which cross-scale connections are permitted, and the model learns how much weight to assign to each connection.

We incorporate Cross-Patch Attention into CPformer, a Multi-Scale Cross-Patch Transformer for multivariate time series forecasting. For each variable, CPformer partitions the same input sequence using a configurable set of patch lengths. Scale-specific linear projections map the patches into a shared embedding space, and a single Transformer encoder processes the resulting tokens jointly. Within each scale, CPformer adapts the local and strided attention patterns of Dozer Attention~\citep{dozer} to capture dependencies between neighboring patches and between regularly spaced patches. These connections allow the model to relate events at different times, while inter-scale attention links representations of shared observations. A learned linear layer combines the predictions from scale-specific forecasting heads into the final forecast.

Our main contributions are summarized as follows.
\begin{itemize}
    \item We introduce Cross-Patch Attention, which models intra-scale dependencies through local and strided connections and inter-scale dependencies through bidirectional connections between temporally overlapping patches. The overlap rule applies to any pair of scales, even when their patch boundaries do not align.

    \item We develop CPformer, a single-encoder Transformer that jointly processes patches across a configurable number of temporal scales, each with an independently specified patch length, and learns to fuse scale-specific forecasts.

    \item We evaluate CPformer against six baselines on nine benchmark datasets. CPformer achieves the lowest mean absolute error (MAE) in 33 of 36 dataset horizon combinations and the lowest mean squared error (MSE) in 11, including ties. Furthermore, for the evaluated 720-step input configuration, Cross-Patch Attention reduces the number of permitted query--key pairs by 85.7\% relative to full multi-scale self-attention.
\end{itemize}

\section{Related Work}
\label{sec:related_work}

\subsection{Time Series Forecasting}

Linear models and multilayer perceptrons (MLPs) provide competitive baselines for long-term forecasting. DLinear~\citep{linear} applies separate linear projections to trend and seasonal components, whereas RLinear~\citep{li2026rlinear} pairs a single linear projection with reversible instance normalization. TiDE~\citep{das2023tide} uses an MLP encoder--decoder to capture nonlinear temporal dependencies and incorporate covariates.

Autoformer~\citep{autoformer} combines progressive decomposition with autocorrelation to aggregate information at recurring lags. FEDformer~\citep{fedformer} complements decomposition with frequency-domain operations to capture global patterns. Sparse attention methods differ in how they select query--key pairs. Informer~\citep{informer} uses ProbSparse attention to select a subset of queries and distills intermediate representations to shorten the sequence. Dozerformer~\citep{dozer} uses local windows and fixed strides to select keys in self-attention and expands the available history for more distant forecast steps in cross-attention. CPformer adapts the local and strided connections within each patch scale.

Tokens can represent temporal segments or entire variables. PatchTST~\citep{patchtst} encodes fixed-length patches independently for each variable using shared Transformer parameters. iTransformer~\citep{itransformer} embeds each variable as a token and models dependencies across variables. TimeXer~\citep{timexer} links these two representations through a global token that connects target-variable patches to exogenous variables. SRSNet~\citep{srsnet} learns which patches to select and how to order them before prediction with an MLP. With multiple patch lengths, a further design choice is how to combine representations across resolutions.

\subsection{Multi-Scale Modeling for Multivariate Time Series Forecasting}

Multi-scale forecasting models differ in how they construct temporal representations. SCINet~\citep{scinet} recursively separates even- and odd-indexed observations and models their interactions through convolutions. TimesNet~\citep{timesnet} reshapes sequences according to dominant periods to capture variation within and across periods. Crossformer~\citep{crossformer} progressively merges adjacent segments to form coarser representations.

A second distinction concerns when information passes between scales. MTST~\citep{zhang2024mtst} applies self-attention independently within each scale-specific branch and fuses branch outputs at each layer. MTPNet~\citep{multiscale} transfers features between successive levels of a Transformer pyramid. MSFT~\citep{qiao2025msft}, a fine-tuning method for time series foundation models, first applies self-attention within each scale and then fuses temporally aligned tokens in both directions between adjacent scales.

Cross-scale interactions can also occur directly within attention. Pyraformer~\citep{pyraformer} connects neighboring nodes within each scale and uses parent--child links between adjacent scales. UniLF~\citep{zhou2025unilf} assigns separate heads to intra-scale and inter-scale attention, allowing inter-scale heads to attend to all tokens at other scales.

CPformer combines intra-scale and inter-scale connections in a single attention mechanism. As shown in Figure~\ref{fig:attention_blocks}, the diagonal blocks encode within-scale interactions. The off-diagonal blocks permit attention between patches at different scales if and only if they share at least one observed time step. For adjacent scales with nested partitions, this rule can reproduce parent--child links. It also accommodates non-nested partitions and links nonadjacent scales directly. For example, consider patch lengths of 6, 10, and 15. The patch spanning steps~7--12 can attend directly to two ten-step patches (steps~1--10 and~11--20) and one fifteen-step patch (steps~1--15).
\section{Method}

\subsection{Framework}
\begin{figure}[htbp]
    \centering
    \includegraphics[width=\linewidth]{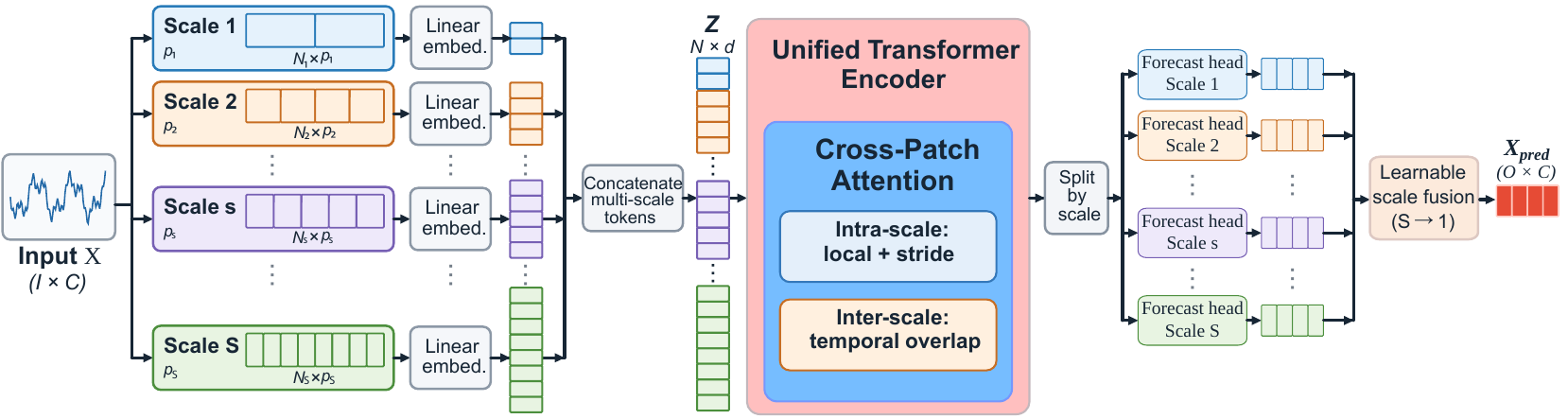}
    \caption{CPformer architecture. For each variable, the encoder
    processes tokens from all $S$ scales jointly. The model then splits
    the encoded tokens by scale and fuses the resulting forecasts.}
    \label{fig:Architecture}
\end{figure}

Let $\mathbf X\in\mathbb R^{I\times C}$ denote the history of $C$ variables over $I$ time steps. CPformer maps $\mathbf X$ to an $O$-step forecast $\mathbf X_{\mathrm{pred}}\in\mathbb R^{O\times C}$. As shown in Figure~\ref{fig:Architecture}, CPformer partitions each variable's history at $S$ temporal resolutions. A single Transformer encoder uses Cross-Patch Attention to process all scales jointly. Each scale produces an $O$-step forecast, and a learned affine map combines the forecasts at each step.

Before patching, we apply reversible instance normalization (RevIN)~\citep{kim2021reversible}. RevIN standardizes each variable using the mean and standard deviation of its input window and then applies a learned affine transformation. For a batch of $B$ examples, CPformer processes $BC$ series independently, sharing the patch projections, encoder, and forecasting heads across variables. 
CPformer adopts the channel-independent design of PatchTST~\citep{patchtst}. Accordingly, we describe the model for a single normalized time series \(\mathbf X_c=(x^c_0,\ldots,x^c_{I-1})\) and omit the channel index \(c\) until the prediction stage.

\subsection{Multi-Scale Patching}
CPformer supports a configurable number of temporal scales specified by an ordered list of positive integer patch sizes \((p_1,\ldots,p_S)\). The corresponding partitions need not be nested. At scale $s$, we partition the normalized input series $\mathbf X_c$ into $N_s=\lceil I/p_s\rceil$ non-overlapping patches of length $p_s$ and arrange them in chronological order as rows of $\mathbf P^{(s)}\in\mathbb R^{N_s\times p_s}$. To accommodate an incomplete final patch, we apply zero-padding to the right by defining $\tilde x_k=x_k$ for $0\le k<I$ and $\tilde x_k=0$ for $k\ge I$. The $i$-th patch begins at $a_i^{(s)}=(i-1)p_s$ and is given by
\begin{equation}
    \mathbf P^{(s)}_{i}
    =\bigl[\tilde x_{a_i^{(s)}},\,\ldots,\,
    \tilde x_{a_i^{(s)}+p_s-1}\bigr],
    \qquad 1\le i\le N_s.
    \label{eq:cp_patches}
\end{equation}
To map patches of different lengths into a common $d$-dimensional embedding space, we apply a scale-specific affine projection $\phi_s:\mathbb R^{p_s}\rightarrow\mathbb R^d$ to each patch at scale $s$. We then concatenate the resulting token representations along the token dimension to obtain
\begin{equation}
    \mathbf Z=\operatorname{Concat}
    \bigl(\phi_1(\mathbf P^{(1)}),\ldots,
    \phi_S(\mathbf P^{(S)})\bigr)
    \in\mathbb R^{N\times d},
    \qquad N=\sum_{s=1}^S N_s.
    \label{eq:cp_concat}
\end{equation}
Each projection $\phi_s$ is applied independently to \(\mathbf P^{(s)}\) of each scale $s$. Within the concatenated sequence, patch \(i\) at scale \(s\) is assigned the global token index \(g(s,i)=i+\sum_{t=1}^{s-1}N_t\). Each \(\mathbf P^{(s)}\) represents the entire input series \(\mathbf X\) at a temporal resolution determined by the patch length \(p_s\). By concatenating these complementary multi-scale representations, CPformer enables a single Transformer encoder to jointly capture temporal dependencies within and across scales. We apply layer normalization to each token before passing the resulting sequence to the encoder. CPformer employs neither explicit positional embeddings nor scale embeddings.

\subsection{Transformer Encoder with Cross-Patch Attention}
\label{sec:cp_attention}

\begin{figure}[htbp]
    \centering
    \captionsetup[subfigure]{justification=centering,singlelinecheck=false}
    \begin{subfigure}[b]{0.41\linewidth}
        \centering
        \includegraphics[width=\linewidth]{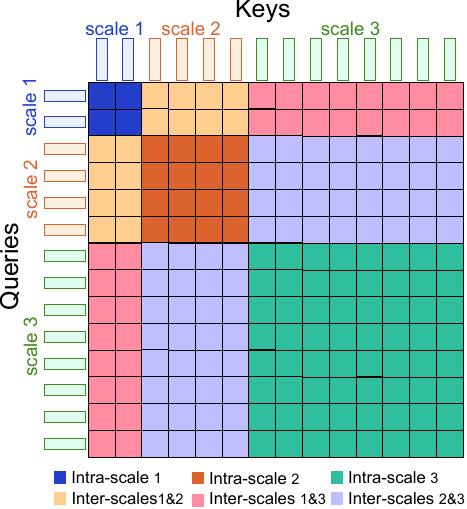}
        \caption{Attention blocks by scale.}
        \label{fig:attention_blocks}
    \end{subfigure}\hfill
    \begin{subfigure}[b]{0.51\linewidth}
        \centering
        % Clip the original plot title while preserving the color bar labels.
        \begin{tikzpicture}
            \node[inner sep=0pt] (mask) {%
                \includegraphics[width=\linewidth]{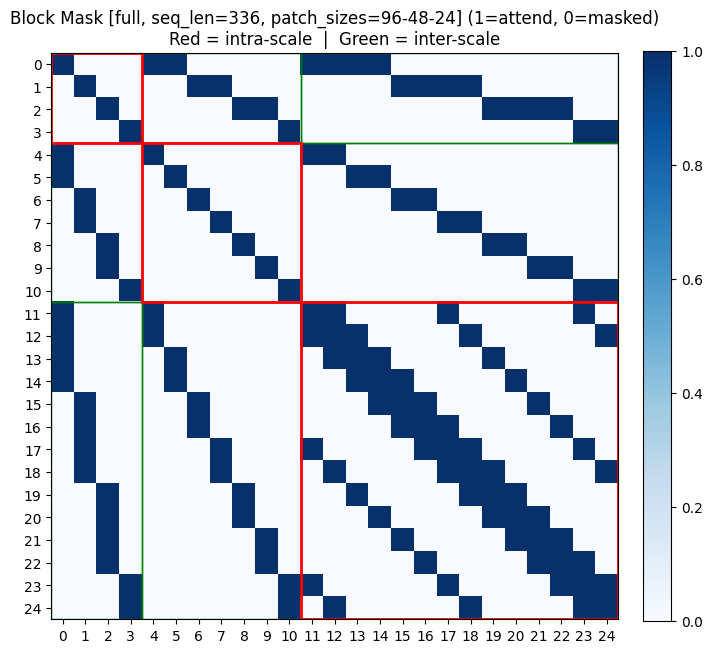}%
            };
            \fill[white] (mask.north west) rectangle
                ([xshift=0.94\linewidth,yshift=-0.071\linewidth]mask.north west);
            \pgfresetboundingbox
            \path[use as bounding box] (mask.south west) rectangle
                ([yshift=-0.062\linewidth]mask.north east);
        \end{tikzpicture}
        \caption{Mask for a 336-step input.}
        \label{fig:attention_mask}
    \end{subfigure}
    \caption{Cross-Patch Attention. (a) Rows index queries and columns index keys.
    (b) Dark cells mark permitted pairs. Both axes reverse the encoder
    order $(24,48,96)$ and display $4$, $7$, and $14$ tokens from coarse to fine.}
    \label{fig:cross_patch_attention}
\end{figure}

Cross-Patch Attention uses one mask to select keys for each query. In Figure~\ref{fig:attention_blocks}, the diagonal blocks connect patches by their distance within a scale. The off-diagonal blocks connect patches across scales by temporal overlap.

\paragraph{Intra-scale attention.}
We adapt the local and stride patterns of Dozer Attention~\citep{dozer} to each scale. Let $\mathcal J_s=\{1,\ldots,N_s\}$, and let $m_s$ and $r_s$ be the nonnegative integer window and stride settings.
For $m_s>0$, the local neighborhood of query $i$ with radius $\ell_s=\lfloor m_s/2\rfloor$ is
\begin{equation}
    \mathcal N^{\mathrm{local}}_s(i)
    =\{j\in\mathcal J_s : |i-j|\le\ell_s\}.
    \label{eq:cp_local}
\end{equation}
For $r_s>0$, the stride neighborhood with spacing $\kappa_s=r_s+1$ is
\begin{equation}
    \mathcal N^{\mathrm{stride}}_s(i)
    =\{j\in\mathcal J_s : |i-j|\bmod\kappa_s=0\}.
    \label{eq:cp_stride}
\end{equation}
A zero setting makes the corresponding set empty. Each key appears at most once in the combined neighborhood
\begin{equation}
    \mathcal N^{\mathrm{intra}}_s(i)
    =\mathcal N^{\mathrm{local}}_s(i)
    \cup\mathcal N^{\mathrm{stride}}_s(i).
    \label{eq:cp_intra}
\end{equation}
Local connections capture short-term temporal variations, while stride connections enable interactions between regularly spaced patches, facilitating the modeling of recurring temporal patterns over longer intervals.
At the finest scale in Figure~\ref{fig:attention_mask}, the local pattern permits absolute offsets of $0$ and $1$. The stride pattern adds offsets of $6$ and $12$. At the two coarser scales, each query attends only to itself within its scale.

\paragraph{Overlap-guided inter-scale attention.}
We compare patches across scales using their positions in the original series. With time steps indexed from zero, the observed portion of patch $i$ at scale $s$ spans the half-open interval
\begin{equation}
    \mathcal I_i^{(s)}=[a_i^{(s)},b_i^{(s)}),\qquad
    a_i^{(s)}=(i-1)p_s,\qquad b_i^{(s)}=\min(ip_s,I).
    \label{eq:cp_support}
\end{equation}
The endpoint $b_i^{(s)}$ excludes padding. For $s\ne t$, the number
of shared observations is
\begin{equation}
    \omega_{ij}^{(s,t)}
    =\max\!\left\{0,\,
      \min(b_i^{(s)},b_j^{(t)})-\max(a_i^{(s)},a_j^{(t)})\right\}.
    \label{eq:cp_overlap}
\end{equation}
Patches at distinct scales can attend directly to each other if and only if $\omega_{ij}^{(s,t)}>0$. This rule applies to every pair of scales, even when patch boundaries do not align.

The overlap criterion also accommodates non-nested partitions. For example, a six-step patch spanning \([6,12)\) shares four observations with the ten-step patch spanning \([0,10)\) and two observations with the patch spanning \([10,20)\). Both coarser patches are therefore eligible for direct inter-scale attention, allowing the finer-scale patch to incorporate temporal context from both intervals.

% The implementation tests nominal endpoints. Since all patches start
% before I, clipping both endpoints at I preserves the binary test.
\paragraph{Joint masked attention.}
For query row $u=g(s,i)$ and key row $v=g(t,j)$, we combine
the intra-scale attention and inter-scale attention in a single additive mask $\mathbf M$ as follows:
\begin{equation}
    M_{uv}=
    \begin{cases}
        0, & s=t \text{ and } j\in\mathcal N^{\mathrm{intra}}_s(i),\\
        0, & s\ne t \text{ and } \omega_{ij}^{(s,t)}>0,\\
        -\infty, & \text{otherwise}.
    \end{cases}
    \label{eq:cp_mask}
\end{equation}
All encoder layers, attention heads, and variables share the same attention mask, although the number of eligible keys may vary across queries. For each attention head $h$, learned affine projections map the current token representations to queries, keys, and values $\mathbf Q_h,\mathbf K_h,\mathbf V_h\in\mathbb R^{N\times d_h}$, where $d_h=\lfloor d/H\rfloor$ and $H$ denotes the number of attention heads. Cross-Patch Attention is computed as
\begin{equation}
    \mathbf A_h=\operatorname{softmax}\!\left(
        \frac{\mathbf Q_h\mathbf K_h^\top}{\sqrt{d_h}}+\mathbf M
    \right),\qquad
    \mathbf U_h= \mathbf A_h\mathbf V_h.
    \label{eq:cp_attention}
\end{equation}
where $\mathbf A_h$ and $\mathbf U_h$ denote the attention weight matrix and output of head $h$, respectively. 
For each query, a single softmax operation jointly normalizes the attention scores of all eligible keys within and across scales. Temporal overlap determines whether patches at different scales can directly attend to one another. The attention score is computed from the query–key dot product without explicitly incorporating the overlap length. Although the attention mask is symmetric, the resulting attention weights need not be symmetric.

\paragraph{Encoder layer.}
Each encoder layer concatenates the outputs of all attention heads and projects the resulting representation back to \(d\) dimensions denoted as $\mathbf U\in\mathbb R^{N\times d}$ . The feed-forward sublayer first maps each token to \(p_1 f\) dimensions via a pointwise projection, where \(f\) denotes the width hyperparameter. It then sequentially applies a GELU activation, dropout, a depthwise convolution with a kernel size of three, and a second pointwise projection back to \(d\) dimensions. Both the attention and feed-forward sublayers conclude with dropout, residual addition, and layer normalization. Because the depthwise convolution operates along the concatenated token sequence, it can exchange information between the last token of one scale and the first token of the next, even when the attention mask precludes direct attention between them. A final layer normalization is applied before the sequence is split into its constituent scales.

\subsection{Multi-Scale Prediction Fusion}
The transformer encoder's output $\mathbf U$ is then split into multi-scales denoted as $\mathbf U^{(1)},\ldots,\mathbf U^{(S)}$.
For variable $c$, the forecasting head at scale $s$ utilizes the
encoder's output $\mathbf U_c^{(s)}\in\mathbb R^{N_s\times d}$ to predict the future $O$-step forecast as follows:

\begin{equation}
    \hat{\mathbf X}_{c}
    =\operatorname{Linear}\bigl(\operatorname{Concat} \bigl(\operatorname{Linear}(\mathbf U_c^{(1)})
      ,\ldots,\operatorname{Linear}(\mathbf U_c^{(S)})\bigr)\bigr),
    \label{eq:cp_head}
\end{equation}
where $\hat{\mathbf X}_c\in\mathbb R^{O}$ represents the predictions of the future $O$ time steps of variable $c$. Lastly, concatenating predictions for all $C$ variables and applying Inverting RevIN for each variable yields $\mathbf X_{\mathrm{pred}}\in \mathbb R^{O\times C}$.

\section{Experiments}
\subsection{Experimental Setup}
\paragraph{Datasets}
We conducted experiments on nine time-series forecasting benchmarks: ETTh1, ETTh2, ETTm1, ETTm2, Traffic, Electricity, Weather, Exchange, and ILI. The four ETT datasets~\citep{informer} contain electricity transformer measurements, with ETTh sampled hourly and ETTm sampled at 15-minute intervals. Traffic and Electricity contain road traffic and electricity consumption measurements, respectively. Weather contains meteorological observations, Exchange contains currency exchange rates, and ILI contains influenza-like illness surveillance data. Together, these datasets cover applications in energy, transportation, meteorology, finance, and public health.

\paragraph{Baseline Methods}
We evaluate CPformer against six baselines spanning Transformer-based, convolution-based, and linear forecasting approaches. TimeXer~\citep{timexer} is a Transformer-based model designed to incorporate exogenous information when forecasting endogenous variables. iTransformer~\citep{itransformer} represents individual variables as tokens and applies attention to capture cross-variable dependencies. PatchTST~\citep{patchtst} divides time series into temporal patches and adopts a channel-independent Transformer architecture. Crossformer~\citep{crossformer} captures cross-time and cross-dimension dependencies through dimension-segment-wise embeddings and two-stage attention. TimesNet~\citep{timesnet} models temporal variations within and across periods by transforming one-dimensional time series into two-dimensional representations. DLinear~\citep{linear} decomposes the input into trend and seasonal components and applies linear layers to generate their forecasts.
The baseline results in Table~\ref{tab:main_results} for ETT, Traffic, Electricity, and Weather are reported from the TimeXer study~\citep{timexer}.

\paragraph{Implementation Details}
We fix the input length to $I=96$ time steps across all nine datasets for the main forecasting experiments. We evaluate forecasting horizons $O\in\{96,192,336,720\}$ for all datasets except ILI, for which we use $O\in\{24,36,48,60\}$. Each forecasting horizon is expressed in time steps at the native sampling frequency of the corresponding dataset.

We train CPformer by minimizing the $\ell_1$ loss using the Adam optimizer with $\beta_1=0.9$ and $\beta_2=0.99$. The batch size is set to 32 for all configurations except Traffic with $O=720$, for which it is reduced to 16. We select the initial learning rate through a grid search over $\{5\times10^{-5},\,10^{-4},\,5\times10^{-4},\,10^{-3}\}$ and adjust it during training using a cosine annealing schedule.

\begin{table}[htbp]
\centering
\caption{Long-term forecasting results on benchmark datasets. Lower values are better. Best results are shown in \textbf{bold}, and second-best results are \underline{underlined}.}
\label{tab:main_results}
\setlength{\tabcolsep}{2.5pt}
\renewcommand{\arraystretch}{1.05}
\scriptsize
\resizebox{\textwidth}{!}{%
\begin{tabular}{llcccccccccccccc}
\toprule
\multicolumn{2}{c|}{Methods}
& \multicolumn{2}{c}{\textbf{CPformer}}
& \multicolumn{2}{c}{\textbf{TimeXer}}
& \multicolumn{2}{c}{\textbf{iTransformer}}
& \multicolumn{2}{c}{\textbf{PatchTST}}
& \multicolumn{2}{c}{\textbf{Crossformer}}
& \multicolumn{2}{c}{\textbf{TimesNet}}
& \multicolumn{2}{c}{\textbf{DLinear}} \\
\cmidrule(lr){1-2}
\cmidrule(lr){3-4}
\cmidrule(lr){5-6}
\cmidrule(lr){7-8}
\cmidrule(lr){9-10}
\cmidrule(lr){11-12}
\cmidrule(lr){13-14}
\cmidrule(lr){15-16}
\multicolumn{2}{c|}{Metrics} & MSE & MAE & MSE & MAE & MSE & MAE & MSE & MAE
 & MSE & MAE & MSE & MAE & MSE & MAE \\
\midrule
\multirow{4}{*}{\rotatebox{90}{ETTh1}} & 96 & \textbf{0.381} & \textbf{0.387} & \underline{0.382} & 0.403 & 0.386 & 0.405 & 0.414 & 0.419 & 0.423 & 0.448 & 0.384 & 0.402 & 0.386 & \underline{0.400} \\
 & 192 & \underline{0.434} & \textbf{0.418} & \textbf{0.429} & 0.435 & 0.441 & 0.436 & 0.460 & 0.445 & 0.471 & 0.474 & 0.436 & \underline{0.429} & 0.437 & 0.432 \\
 & 336 & \textbf{0.467} & \textbf{0.435} & \underline{0.468} & \underline{0.448} & 0.487 & 0.458 & 0.501 & 0.466 & 0.570 & 0.546 & 0.491 & 0.469 & 0.481 & 0.459 \\
 & 720 & \textbf{0.469} & \textbf{0.457} & \textbf{0.469} & \underline{0.461} & 0.503 & 0.491 & \underline{0.500} & 0.488 & 0.653 & 0.621 & 0.521 & 0.500 & 0.519 & 0.516 \\
\midrule
\multirow{4}{*}{\rotatebox{90}{ETTh2}} & 96 & \underline{0.292} & \textbf{0.333} & \textbf{0.286} & \underline{0.338} & 0.297 & 0.349 & 0.302 & 0.348 & 0.745 & 0.584 & 0.340 & 0.374 & 0.333 & 0.387 \\
 & 192 & \underline{0.364} & \textbf{0.382} & \textbf{0.363} & \underline{0.389} & 0.380 & 0.400 & 0.388 & 0.400 & 0.877 & 0.656 & 0.402 & 0.414 & 0.477 & 0.476 \\
 & 336 & \textbf{0.405} & \textbf{0.416} & \underline{0.414} & \underline{0.423} & 0.428 & 0.432 & 0.426 & 0.433 & 1.043 & 0.731 & 0.452 & 0.452 & 0.594 & 0.541 \\
 & 720 & \underline{0.411} & \textbf{0.431} & \textbf{0.408} & \underline{0.432} & 0.427 & 0.445 & 0.431 & 0.446 & 1.104 & 0.763 & 0.462 & 0.468 & 0.831 & 0.657 \\
\midrule
\multirow{4}{*}{\rotatebox{90}{ETTm1}} & 96 & \textbf{0.316} & \textbf{0.339} & \underline{0.318} & \underline{0.356} & 0.334 & 0.368 & 0.329 & 0.367 & 0.404 & 0.426 & 0.338 & 0.375 & 0.345 & 0.372 \\
 & 192 & 0.372 & \textbf{0.369} & \textbf{0.362} & \underline{0.383} & 0.387 & 0.391 & \underline{0.367} & 0.385 & 0.450 & 0.451 & 0.374 & 0.387 & 0.380 & 0.389 \\
 & 336 & 0.405 & \textbf{0.393} & \textbf{0.395} & \underline{0.407} & 0.426 & 0.420 & \underline{0.399} & 0.410 & 0.532 & 0.515 & 0.410 & 0.411 & 0.413 & 0.413 \\
 & 720 & 0.472 & \textbf{0.431} & \textbf{0.452} & 0.441 & 0.491 & 0.459 & \underline{0.454} & \underline{0.439} & 0.666 & 0.589 & 0.478 & 0.450 & 0.474 & 0.453 \\
\midrule
\multirow{4}{*}{\rotatebox{90}{ETTm2}} & 96 & \underline{0.174} & \textbf{0.251} & \textbf{0.171} & \underline{0.256} & 0.180 & 0.264 & 0.175 & 0.259 & 0.287 & 0.366 & 0.187 & 0.267 & 0.193 & 0.292 \\
 & 192 & \underline{0.239} & \textbf{0.297} & \textbf{0.237} & \underline{0.299} & 0.250 & 0.309 & 0.241 & 0.302 & 0.414 & 0.492 & 0.249 & 0.309 & 0.284 & 0.362 \\
 & 336 & \underline{0.302} & \textbf{0.338} & \textbf{0.296} & \textbf{0.338} & 0.311 & 0.348 & 0.305 & \underline{0.343} & 0.597 & 0.542 & 0.321 & 0.351 & 0.369 & 0.427 \\
 & 720 & \underline{0.401} & \underline{0.395} & \textbf{0.392} & \textbf{0.394} & 0.412 & 0.407 & 0.402 & 0.400 & 1.730 & 1.042 & 0.408 & 0.403 & 0.554 & 0.522 \\
\midrule
\multirow{4}{*}{\rotatebox{90}{Traffic}} & 96 & 0.476 & \textbf{0.264} & \underline{0.428} & 0.271 & \textbf{0.395} & \underline{0.268} & 0.462 & 0.295 & 0.522 & 0.290 & 0.593 & 0.321 & 0.650 & 0.396 \\
 & 192 & 0.499 & \textbf{0.264} & \underline{0.448} & 0.282 & \textbf{0.417} & \underline{0.276} & 0.466 & 0.296 & 0.530 & 0.293 & 0.617 & 0.336 & 0.598 & 0.370 \\
 & 336 & 0.511 & \textbf{0.271} & \underline{0.473} & 0.289 & \textbf{0.433} & \underline{0.283} & 0.482 & 0.304 & 0.558 & 0.305 & 0.629 & 0.336 & 0.605 & 0.373 \\
 & 720 & 0.557 & \textbf{0.288} & 0.516 & 0.307 & \textbf{0.467} & \underline{0.302} & \underline{0.514} & 0.322 & 0.589 & 0.328 & 0.640 & 0.350 & 0.645 & 0.394 \\
\midrule
\multirow{4}{*}{\rotatebox{90}{Electricity}} & 96 & 0.151 & \textbf{0.234} & \textbf{0.140} & 0.242 & \underline{0.148} & \underline{0.240} & 0.195 & 0.285 & 0.219 & 0.314 & 0.168 & 0.272 & 0.197 & 0.282 \\
 & 192 & 0.164 & \textbf{0.246} & \textbf{0.157} & 0.256 & \underline{0.162} & \underline{0.253} & 0.199 & 0.289 & 0.231 & 0.322 & 0.184 & 0.289 & 0.196 & 0.285 \\
 & 336 & 0.180 & \textbf{0.263} & \textbf{0.176} & 0.275 & \underline{0.178} & \underline{0.269} & 0.215 & 0.305 & 0.246 & 0.337 & 0.198 & 0.300 & 0.209 & 0.301 \\
 & 720 & \underline{0.218} & \textbf{0.294} & \textbf{0.211} & \underline{0.306} & 0.225 & 0.317 & 0.256 & 0.337 & 0.280 & 0.363 & 0.220 & 0.320 & 0.245 & 0.333 \\
\midrule
\multirow{4}{*}{\rotatebox{90}{Weather}} & 96 & 0.163 & \textbf{0.199} & \textbf{0.157} & \underline{0.205} & 0.174 & 0.214 & 0.177 & 0.218 & \underline{0.158} & 0.230 & 0.172 & 0.220 & 0.196 & 0.255 \\
 & 192 & 0.209 & \textbf{0.241} & \textbf{0.204} & \underline{0.247} & 0.221 & 0.254 & 0.225 & 0.259 & \underline{0.206} & 0.277 & 0.219 & 0.261 & 0.237 & 0.296 \\
 & 336 & \underline{0.266} & \textbf{0.283} & \textbf{0.261} & \underline{0.290} & 0.278 & 0.296 & 0.278 & 0.297 & 0.272 & 0.335 & 0.280 & 0.306 & 0.283 & 0.335 \\
 & 720 & \underline{0.342} & \textbf{0.334} & \textbf{0.340} & \underline{0.341} & 0.358 & 0.349 & 0.354 & 0.348 & 0.398 & 0.418 & 0.365 & 0.359 & 0.345 & 0.381 \\
\midrule
\multirow{4}{*}{\rotatebox{90}{Exchange}} & 96 & \textbf{0.082} & \textbf{0.200} & 0.090 & \underline{0.209} & \underline{0.088} & \underline{0.209} & 0.094 & 0.212 & 0.256 & 0.367 & 0.107 & 0.234 & 0.098 & 0.233 \\
 & 192 & \textbf{0.181} & \textbf{0.302} & 0.195 & 0.314 & \textbf{0.181} & 0.305 & \underline{0.182} & \underline{0.304} & 0.469 & 0.508 & 0.226 & 0.344 & 0.186 & 0.325 \\
 & 336 & 0.347 & \underline{0.425} & \underline{0.346} & 0.426 & \textbf{0.331} & \textbf{0.417} & \underline{0.346} & 0.429 & 0.977 & 0.764 & 0.367 & 0.448 & \textbf{0.331} & 0.435 \\
 & 720 & 0.898 & 0.717 & 0.905 & 0.721 & \underline{0.824} & \underline{0.689} & 0.946 & 0.730 & 1.617 & 1.028 & 0.964 & 0.746 & \textbf{0.821} & \textbf{0.688} \\
\midrule
\multirow{4}{*}{\rotatebox{90}{ILI}} & 24 & \textbf{1.283} & \textbf{0.683} & 2.677 & 1.038 & 3.153 & 1.210 & 2.697 & 1.072 & 3.934 & 1.356 & \underline{2.317} & \underline{0.934} & 4.541 & 1.605 \\
 & 36 & \textbf{1.311} & \textbf{0.712} & 2.549 & 0.997 & 2.893 & 1.144 & 2.384 & \underline{0.920} & 4.068 & 1.350 & \underline{1.972} & \underline{0.920} & 4.221 & 1.508 \\
 & 48 & \textbf{1.148} & \textbf{0.681} & 2.179 & 0.901 & 2.870 & 1.148 & \underline{2.024} & \underline{0.874} & 3.875 & 1.310 & 2.238 & 0.940 & 4.028 & 1.453 \\
 & 60 & \textbf{1.395} & \textbf{0.754} & 2.554 & 0.998 & 2.939 & 1.168 & \underline{1.993} & \underline{0.901} & 4.093 & 1.356 & 2.027 & 0.928 & 4.169 & 1.460 \\
\bottomrule
\end{tabular}%
}
\end{table}

\subsection{Forecasting Performance}
Table~\ref{tab:main_results} compares CPformer with six baselines on nine datasets. Across the 36 dataset--horizon combinations, CPformer achieves the lowest MAE in 33 cases (including one tie) and the lowest MSE in 11 cases (including two ties). It achieves the lowest MAE at all four horizons on ETTh1, ETTh2, ETTm1, Traffic, Electricity, Weather, and ILI. On ILI, it also achieves the lowest MSE at every horizon.
CPformer achieves the lowest four-horizon mean MAE on eight of the nine datasets. On Exchange, iTransformer has the lowest mean MAE (0.405 versus 0.411 for CPformer). Relative to TimeXer, CPformer reduces mean MAE by 2.86\%, 1.45\%, 3.47\%, and 0.47\% on ETTh1, ETTh2, ETTm1, and ETTm2, respectively. The reductions are 5.40\% on Traffic, 3.89\% on Electricity, 2.40\% on Weather, and 1.56\% on Exchange. The largest reduction occurs on ILI, where CPformer's mean MAE is 28.06\% lower than TimeXer's and 23.97\% lower than that of TimesNet, the strongest baseline on this dataset by mean MAE.
The MSE rankings differ. TimeXer achieves the lowest MSE at every horizon on ETTm2, Electricity, and Weather, while iTransformer leads on Traffic. For example, at a forecast horizon of $O=96$ on Traffic, CPformer has a lower MAE than iTransformer (0.264 versus 0.268) but a higher MSE (0.476 versus 0.395). CPformer's advantage is more consistent for MAE, the metric that corresponds to its $\ell_1$ training objective.

\subsection{Attention Sparsity and Computational Cost}

\paragraph{Attention Sparsity}
\begin{table}[htbp]
\centering
\footnotesize
\setlength{\tabcolsep}{2pt}
\caption{Computational cost of CPformer and its variants on ETTh1 with $I=$ 720 and $O=$ 96. QK pairs denote the number of permitted query--key pairs.}
\label{tab:cpformer_complexity}
\begin{tabular}{@{}llrrr@{}}
\toprule
Scale & Variant & Params (M) & QK pairs & Attn. MFLOPs \\
\midrule
\multirow{2}{*}{Single-scale}
& Vanilla & 2.068 & 900   & 12.90 \\
& Dozer   & 2.068 & 172   & 2.47  \\
\midrule
\multirow{4}{*}{Multi-scale}
& Vanilla   & 2.671 & 2,809 & 40.27 \\
& w/o Inter       & 2.671 & 251   & 3.60  \\
& w/o Intra       & 2.671 & 150   & 2.15  \\
& CPformer (Full) & 2.671 & 401   & 5.75  \\
\bottomrule
\end{tabular}
\end{table}

Table~\ref{tab:cpformer_complexity} compares attention patterns on ETTh1 with input length $I=720$ and forecast horizon $O=96$. The main forecasting experiments use a shorter input ($I=96$). Within each patching configuration, the variants have identical parameter counts because the masks introduce no trainable parameters.
The multi-scale model uses a separate patch projection and forecasting head for each scale, increasing the parameter count from 2.068 to 2.671 million.

For single-scale patching, Dozer attention permits 172 of 900 pairs, a reduction of 80.9\%. With multi-scale patching, CPformer permits 251 intra-scale and 150 inter-scale pairs, or 401 of the 2,809 pairs available under full attention. This 85.7\% reduction describes the connectivity of the mask. The current implementation computes the full query--key score matrix before masking and uses a dense matrix product to aggregate the values. Both operations therefore retain quadratic dependence on the number of tokens.

\paragraph{Model-level computational cost.}
Table~\ref{tab:model_complexity} compares five Transformer-based models on ETTh1 with $I=720$, $O=96$, and a batch size of 32. CPformer has 2.67 million parameters and a reported cost of 33.36 GFLOPs, with 650.7 MB of memory usage. Relative to TimeXer, these figures represent reductions of 66.2\% in parameters, 51.9\% in FLOPs, and 32.2\% in memory usage. The corresponding reductions relative to Crossformer are 93.7\%, 91.7\%, and 76.8\%.
PatchTST and iTransformer use fewer resources than CPformer on all three measures. In the evaluated configurations, PatchTST uses a hidden dimension of 16, compared with 256 for CPformer, and iTransformer attends over seven variable tokens. These differences in model width and tokenization limit the extent to which the observed costs can be attributed to the attention mechanism alone.

\begin{table}[htbp]
    \centering
    \small
    \caption{Comparison of model parameters, computational cost, and memory usage on ETTh1 with an input sequence length of 720 and a prediction length of 96.}
    \label{tab:model_complexity}

    \renewcommand{\arraystretch}{1.3}
    \setlength{\tabcolsep}{3pt}

    \begin{tabular}{lccccc}
        \hline
        Metric & TimeXer & PatchTST & iTransformer & Crossformer & CPformer \\
        \hline
        Parameters (M) $\downarrow$ & 7.90  & 0.155 & 1.00 & 42.48  & 2.67  \\
        FLOPs (G) $\downarrow$      & 69.42 & 1.04  & 0.71 & 401.07 & 33.36 \\
        Memory (MB) $\downarrow$    & 959.5 & 428.8 & 167.0 & 2803.3 & 650.7 \\
        \hline
    \end{tabular}
\end{table}

\subsection{Ablation Studies}
\paragraph{Effect of Multi-Scale Patching.} 
Table~\ref{tab:cpformer_ablation} reports MSE and MAE averaged over four horizons at $I=96$. Under full attention, switching from single-scale to multi-scale patching lowers eight of the ten errors and leaves two unchanged at the reported precision. Both errors decrease on ETTh1, Exchange, and Electricity. On ETTm2, it reduces MAE while MSE remains at 0.281. On Weather, it reduces MSE while MAE remains at 0.265. The largest absolute reduction in MSE occurs on ETTh1 (0.447 to 0.437). With single-scale patching, replacing full attention with Dozer attention lowers both errors only on ETTm2.

\paragraph{Intra-Scale and Inter-Scale Attention.}
Compared with the variant without intra-scale attention, the full model reduces eight of the ten reported errors and ties on two. Adding inter-scale attention reduces both errors on ETTh1, ETTm2, and Electricity. On Exchange and Weather, it leaves MAE unchanged and increases MSE by 0.002 and 0.001, respectively. Even with inter-scale attention disabled, the depthwise convolution can mix tokens at scale boundaries, and the output layer still fuses the scale-specific forecasts.

Relative to multi-scale based on full attention, CPformer reduces both errors on ETTm2, Exchange, and Weather, and ties on both measures on Electricity. On ETTh1, MAE remains at 0.424 and MSE increases from 0.437 to 0.438. Across these five datasets, the absolute differences between the two attention patterns are at most 0.004 in MSE and 0.002 in MAE.

\begin{table*}[htbp]
\centering
\small
\setlength{\tabcolsep}{3pt}
\caption{Ablation results averaged across the evaluated forecasting horizons. The input length is 96 for all datasets. SS and MS denote single-scale and multi-scale patching. SS w/ Dozer is the single-scale CPformer variant with Dozer attention within that scale.}
\label{tab:cpformer_ablation}
\begin{tabular}{@{}lccc*{5}{cc}@{}}
\toprule
& \multicolumn{3}{c}{Components}
& \multicolumn{2}{c}{ETTh1}
& \multicolumn{2}{c}{ETTm2}
& \multicolumn{2}{c}{Exchange}
& \multicolumn{2}{c}{Weather}
& \multicolumn{2}{c}{Electricity} \\
\cmidrule(lr){2-4}
\cmidrule(lr){5-6}
\cmidrule(lr){7-8}
\cmidrule(lr){9-10}
\cmidrule(lr){11-12}
\cmidrule(lr){13-14}
Variant & Multi-scale & Intra & Inter
& MSE & MAE
& MSE & MAE
& MSE & MAE
& MSE & MAE
& MSE & MAE \\
\midrule
SS w/ Vanilla
& \ding{55} & --- & \ding{55}
& 0.447 & 0.427
& 0.281 & 0.322
& 0.382 & 0.415
& 0.247 & 0.265
& 0.179 & 0.260 \\
SS w/ Dozer
& \ding{55} & \ding{51} & \ding{55}
& 0.453 & 0.430
& 0.280 & 0.321
& 0.383 & 0.415
& 0.247 & 0.266
& 0.180 & 0.261 \\
\midrule
w/o Inter
& \ding{51} & \ding{51} & \ding{55}
& 0.446 & 0.427
& 0.280 & 0.321
& \textbf{0.375} & \textbf{0.411}
& \textbf{0.244} & \textbf{0.264}
& 0.179 & 0.260 \\
w/o Intra
& \ding{51} & \ding{55} & \ding{51}
& 0.440 & 0.426
& 0.280 & 0.321
& 0.378 & \textbf{0.411}
& 0.246 & 0.265
& \textbf{0.178} & 0.260 \\
MS w/ Vanilla
& \ding{51} & --- & ---
& \textbf{0.437} & \textbf{0.424}
& 0.281 & 0.321
& 0.381 & 0.413
& 0.246 & 0.265
& \textbf{0.178} & \textbf{0.259} \\
CPformer (Full)
& \ding{51} & \ding{51} & \ding{51}
& 0.438 & \textbf{0.424}
& \textbf{0.279} & \textbf{0.320}
& 0.377 & \textbf{0.411}
& 0.245 & \textbf{0.264}
& \textbf{0.178} & \textbf{0.259} \\
\bottomrule
\end{tabular}
\end{table*}

\begin{figure*}[htbp]
\centering
\includegraphics[width=\textwidth]{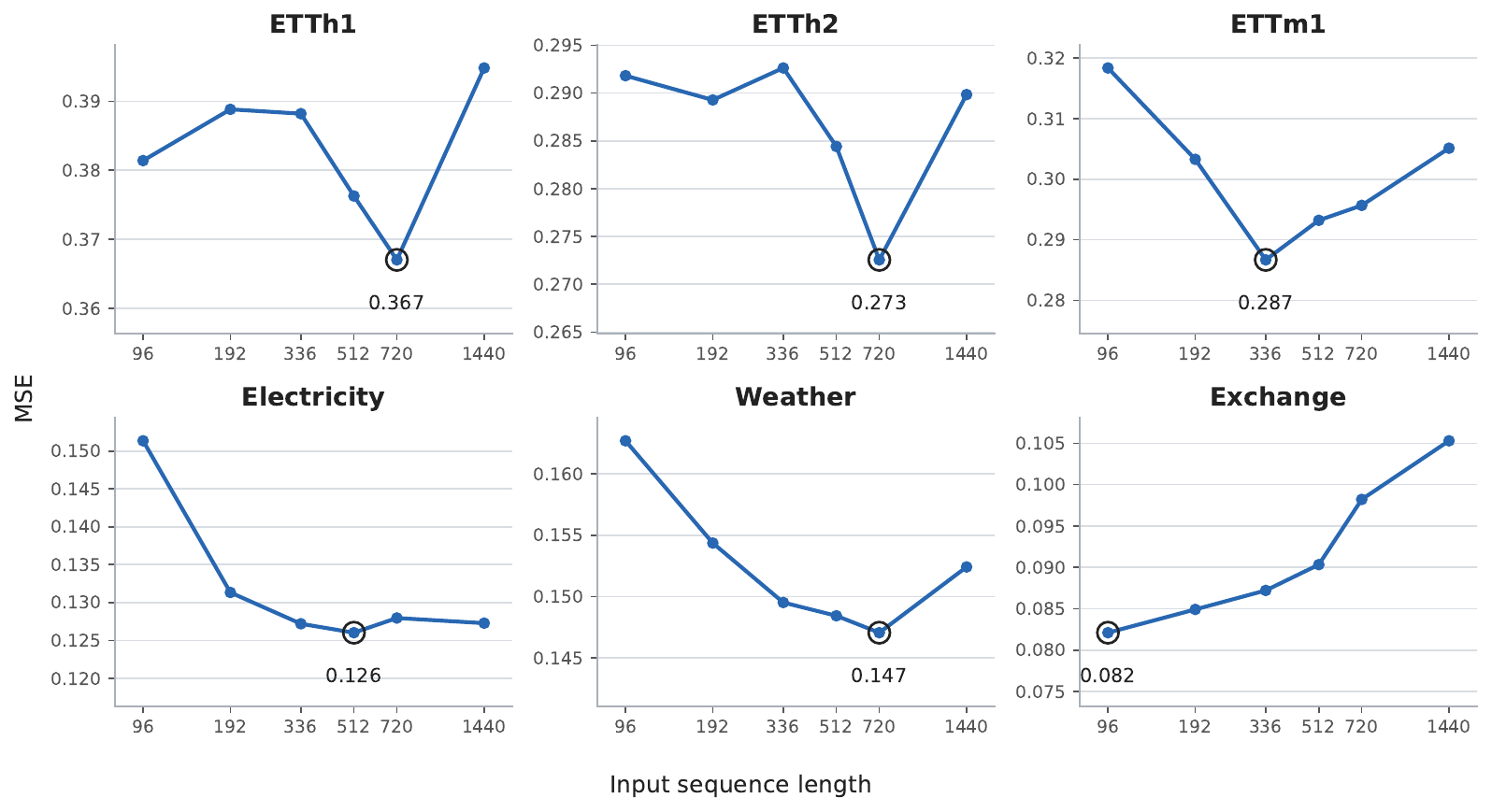}
\caption{
MSE of CPformer across input sequence lengths at a fixed forecasting horizon of $O=96$.
Circles mark the lowest MSE for each dataset.
}
\label{fig:input_length_sensitivity}
\end{figure*}

\paragraph{Effect of Input Sequence Length}
To investigate the influence of historical context on forecasting performance, we evaluate CPformer with input lengths $I\in\{96,192,336,512,720,1440\}$ while setting the horizon at $O=96$.
Figure~\ref{fig:input_length_sensitivity} shows how MSE varies with the amount of historical context on six datasets.

Five datasets attain their lowest MSE at input lengths between 336 and 720 steps. An input of 720 steps yields the lowest MSE on ETTh1, ETTh2, and Weather and remains close to the minimum on ETTm1 and Electricity. On Exchange, the shortest input (\(I=96\)) performs best. Increasing \(I\) from 720 to 1,440 raises MSE on five datasets and has little effect on Electricity. These results support selecting the input length separately for each dataset using validation data.

\subsection{Qualitative Analysis of Forecasts}

\begin{figure}[htbp]
    \centering
    \includegraphics[width=0.9\linewidth]{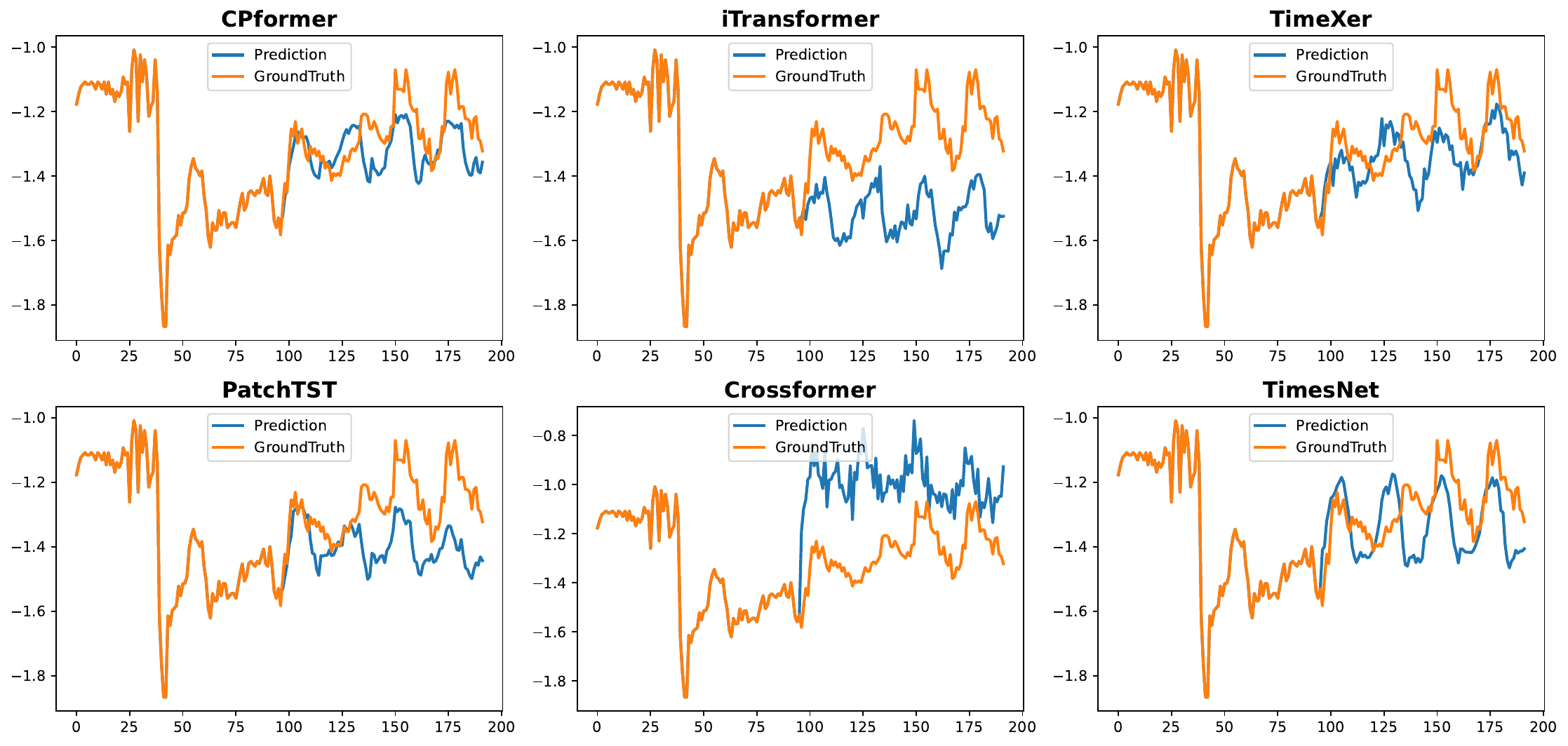}
    \caption{Forecasting example on the ETTh1 dataset for the oil-temperature variable. The first 96 steps show the observed history. The remaining 96 steps compare forecasts (blue) with observations (orange).}
    \label{fig:case_study_etth1}
\end{figure}

Figure~\ref{fig:case_study_etth1} shows oil temperature forecasts for
one ETTh1 test window. All six models use the same 96 observed steps to
predict the next 96 steps. CPformer achieves the lowest MSE on this window
(0.009), followed by TimeXer (0.012), TimesNet (0.016), PatchTST (0.024),
iTransformer (0.068), and Crossformer (0.096).
CPformer captures several turning points but underestimates
the two largest peaks in the latter half of the forecast. PatchTST and
iTransformer tend to underestimate the observed level, whereas Crossformer
overestimates it for much of the forecast. Table~\ref{tab:main_results}
reports aggregate errors across the test set.

\section{Conclusion}

In this paper, we proposed CPformer, a Multi-Scale Cross-Patch Transformer for multivariate time series forecasting. CPformer represents historical observations using multiple patch sizes and employs Cross-Patch Attention to capture dependencies within and across temporal scales. Intra-scale attention models local and regularly spaced relationships, while inter-scale attention connects patches that overlap in time. Experiments on nine benchmark datasets demonstrate strong forecasting performance. These results suggest that combining multi-scale representations with structured attention provides an effective approach to forecasting while substantially restricting the number of permitted attention connections. Future work could explore adaptive selection of patch scales and attention connections and evaluate CPformer on additional datasets and forecasting settings.

% \newpage

\bibliography{ref}
\bibliographystyle{iclr2026_conference}

% \newpage
% \input{sections/10-appendix}

\end{document}